\documentclass[letterpaper, 10 pt, journal, twoside]{IEEEtran} 

\IEEEoverridecommandlockouts                              % This command is only needed if
\makeatletter
\let\NAT@parse\undefined
\makeatother
\usepackage[numbers,sort&compress]{natbib}

\usepackage[pdftex]{graphicx}
\usepackage{amsmath}
\usepackage{amssymb}  % assumes amsmath package installed
\usepackage{subfigure}
\usepackage{subcaption}
\usepackage{multirow}
\usepackage{array,booktabs}
\usepackage{diagbox}
\usepackage{balance}
\usepackage{xspace}
\usepackage{algorithm}
\usepackage{algpseudocode}
\usepackage{adjustbox}
\usepackage{romannum}
\usepackage{booktabs}
\usepackage{multirow}
\usepackage{makecell}
\usepackage{array}
\usepackage{hhline}

\usepackage[final]{hyperref}
\hypersetup{
 colorlinks=true,
 linkcolor=magenta,
 filecolor=magenta,
 urlcolor=magenta,
 citecolor=magenta
}
\usepackage{cleveref}
\crefname{figure}{Fig.}{Figs.}
\Crefname{figure}{Fig.}{Figs.}
\usepackage[font=small]{caption}
\usepackage{rpm_SIunits}
\usepackage{rpm_acronyms}
\usepackage{rpm_math}
\usepackage{rpm_misc}
\usepackage{bbm}

\usepackage{textcomp}

\DeclareMathOperator*{\argmax}{arg\,max}

\usepackage{soul,color}
\usepackage{lipsum}
\usepackage{dsfont}

\usepackage[dvipsnames]{xcolor}
\usepackage{colortbl}

\usepackage{amssymb}% http://ctan.org/pkg/amssymb
\usepackage{pifont}% http://ctan.org/pkg/pifont
\usepackage{tikz} % \checkmark
\usepackage{subcaption}
\usepackage{caption}

\title{\LARGE \bf Post-Grasp Retrieval in Cluttered Scenes \\ 
via Zero-Shot VLM-guided Spatial Reasoning and Active Perception}

\author{Seunghoon Jeong$^{1}$, Eric Minjun Kim$^{1}$, Hansol Ryu$^{1}$, Jeongho Noh$^{1}$ and Ayoung Kim$^{1*}$

\thanks{Manuscript received: August 5, 2026; Revised October 14, 2026; Accepted November 10, 2026. This paper was recommended for publication by Editor Markus Vincze upon evaluation of the Associate Editor and Reviewers’ comments. \textit{(Corresponding author: Ayoung Kim)}}

\thanks{This work was partly supported by the National Research Foundation of Korea (NRF) grant funded by the Korea government (MSIT) (No. RS-2023-00241758), Hyundai Motor Company and Kia, and Institute of Information \& communications Technology Planning \& Evaluation (IITP) grant funded by the Korea government(MSIT) [NO.RS-2021-II211343, Artificial Intelligence Graduate School Program (Seoul National University)].}

\thanks{$^{1}$S. Jeong, E. Kim, H. Ryu, J. Noh and A. Kim are with the Department of Mechanical Engineering, Seoul National University, South Korea. {\tt\small [shoon0602, mjkim24me, hansol02ryu, shwjdgh3842, ayoungk]@snu.ac.kr}}

\thanks{Digital Object Identifier (DOI): see top of this page.}
}

\begin{document}

\maketitle

\begin{abstract}
Safe manipulation in cluttered scenes requires robots to retrieve grasped objects while limiting unintended disturbance to surrounding objects that may be in contact with, supporting, or constraining the target. 
Conventional planners can fail or become overly conservative when the grasped object is already touching nearby objects, while most learning-based policies do not account for disturbance during the retrieval stage.
To address this, we propose a disturbance-aware post-grasp retrieval framework that selects a 3D extraction direction for retrieving a grasped object from clutter. The voxel-based active perception module acquires informative views, while the VLM aggregation converts image-level directional reasoning into a 3D retrieval direction field. Combined with TSDF-based geometric scoring, our method selects directions that balance semantic plausibility and geometric feasibility. Experiments in simulation and the real-world show that our method reduces environmental disturbance, maintains a consistently high post-grasp success rate, and remains robust to incomplete geometry. In simulation, it reduces translational and rotational disturbance by 48.9\% and 37.8\% compared with cuRobo planning with incomplete geometry, and by 56.8\% and 51.3\% compared with the FetchBench imitation learning baseline.
We make our code available at \href{https://github.com/HFTshoon/post-grasp-retrieval.git}{https://github.com/HFTshoon/post-grasp-retrieval.git}.
\end{abstract}

\begin{IEEEkeywords}
Perception for Grasping and Manipulation, Manipulation Planning, Semantic Scene Understanding
\end{IEEEkeywords}

\section{Introduction}

\IEEEPARstart{R}{obotic} manipulation requires robots to physically interact with objects in a given environment to accomplish tasks such as pick-and-place \cite{lobbezoo2021reinforcement}, part assembly \cite{wu2023leveraging, zhan2020generative}, object extraction \cite{wada2022safepicking, li2024broadcasting}, and rearrangement \cite{cheong2020relocate}. In cluttered scenes, however, moving a target object can unintentionally disturb surrounding objects when nearby objects are touching, supporting, or stacked against the target. While such interactions may sometimes be intentional, for example when removing obstacles before grasping a target \cite{qian2024thinkgrasp, jiao2025free}, unintended disturbances can damage fragile objects, degrade product quality, or significantly change the scene state \cite{ling2025impact, kootstra2021selective}. Therefore, minimizing unnecessary disturbance is a key requirement for manipulation in cluttered environments. In this work, we formulate this as the central objective of post-grasp retrieval planning, where the robot must move the target object out of clutter after the approach and grasp stages.

\begin{figure}[t]
  \centering
  \includegraphics[width=1\linewidth]{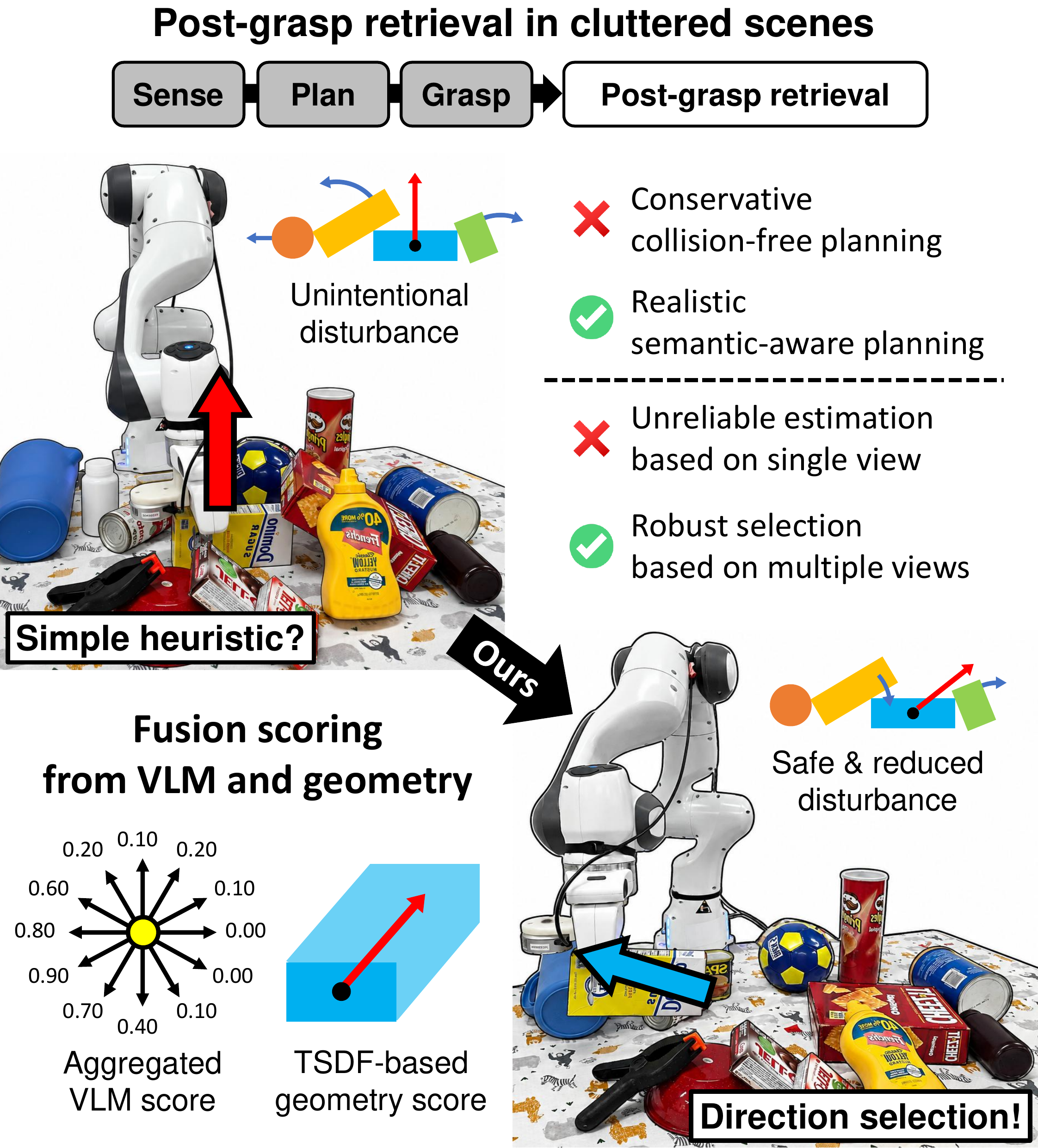}
  % \fbox{\rule{0pt}{0.4\columnwidth} \rule{1.0\columnwidth}{0pt}}
  \caption{Post-grasp retrieval in cluttered scenes. Our method selects a safe retrieval direction by fusing VLM direction scores with TSDF-based geometric clearance, enabling realistic post-grasp retrieval with minimal disturbance to surrounding objects.}
  \label{fig:fig1}
  \vspace{-6mm}
\end{figure}

Post-grasp \textit{retrieval} planning is more challenging than pre-grasp \textit{approach} planning because the robot must reason not only about the arm motion, but also about how the grasped object interacts with surrounding clutter. Nevertheless, this problem remains relatively underexplored and is often handled with simple heuristics or motion planning \cite{kuffner2000rrt, sundaralingam2023curobo}. In densely piled clutter, where objects are already in contact, a strictly collision-free path may not exist, causing conventional planners to fail or become overly conservative. Learning-based methods \cite{wada2022safepicking, han2025fetchbench, liu2025fetchbot} trained on synthetic data can account for scene disturbance to some extent, but they often struggle to generalize across diverse object arrangements and categories, and remain susceptible to the sim-to-real gap. Another key challenge arises from partial observability, as retrieval-critical contacts and spatial relationships are often hidden from a single view. This forces fixed-view methods to make decisions from incomplete evidence, either by ignoring unobserved regions or by inferring them \cite{liu2025fetchbot}, leading to inaccurate scene understanding and unreliable decisions.

To address these challenges, we propose zero-shot VLM-guided retrieval reasoning that aggregates image-level predictions into a 3D retrieval direction field. 
We formulate post-grasp retrieval as a decluttering stage before subsequent manipulation, and cast it as a 3D direction selection problem, where the robot evaluates candidate extraction directions and selects the most suitable one. The VLM independently reasons about each view and provides directional retrieval cues, which are combined across views to build a 3D retrieval prior. This enables the robot to exploit semantic cues without task-specific training, favoring open-space directions while penalizing directions likely to disturb fragile, unstable, or tightly packed objects, as shown in Fig. \ref{fig:fig1}.

The resulting retrieval prior is refined with an explicit TSDF-based geometric score, enabling the robot to select directions that are not only semantically plausible but also geometrically feasible. 
To support retrieval reasoning, our pipeline uses voxel-based active perception to acquire a compact set of informative views rather than relying on fixed views, with the view selection process improved by voxel scoring based on surface proximity and observation history.
Experiments demonstrate that our framework improves retrieval robustness while reducing environmental disturbance compared with heuristic, planning-based, VLM-based, and imitation learning baselines. Our contributions include:

\begin{itemize}
     \item \textbf{3D retrieval direction field from aggregated VLM outputs:}
    We aggregate zero-shot, image-wise VLM predictions into an explicit 3D retrieval direction field and combine it with TSDF-based geometric scoring, integrating semantic reasoning with geometric feasibility for disturbance-aware retrieval.
    
    \item \textbf{Active perception for informative view acquisition:}
    We propose a voxel-based active perception framework that prioritizes unseen regions near the target object and penalizes uninformative observations, enabling adaptive viewpoint selection for scene understanding.
    
    \item \textbf{Evaluation of retrieval across various scenes:}
    We demonstrate through both simulation and real-world experiments that our method achieves a favorable balance between retrieval success and scene disturbance while mitigating critical contact risks.
\end{itemize}

\section{Related Work}

\subsection{Retrieval-Aware Manipulation in Cluttered Scenes}

To perform manipulation in unconstrained cluttered scenes composed of unseen objects, learning-based methods are commonly used to predict 6-DoF grasp poses from RGB-D observations or point clouds \cite{fang2020graspnet, sundermeyer2021contact}. Among them, Contact-GraspNet \cite{sundermeyer2021contact} considers the local scene around candidate contact points, reflecting the dependence of grasp feasibility on the target object's surroundings. This observation also applies after grasping when the robot must retrieve the grasped object, where the retrieval direction can induce contacts, disturb nearby objects, and affect task success.

Motion planning methods such as RRT-Connect \cite{kuffner2000rrt} and cuRobo \cite{sundaralingam2023curobo} can be applied to post-grasp retrieval, but they are prone to errors caused by incomplete scene information under partial observation and may fail when avoiding contact is impractical in dense clutter. FetchBench \cite{han2025fetchbench} focuses on post-grasp robot motion and evaluates success based on whether the target object can be extracted without moving surrounding objects. FetchBot \cite{liu2025fetchbot} further addresses this problem by generating large-scale synthetic cluttered scenes and collecting expert retrieval trajectories using a reinforcement learning policy with rewards related to scene disturbance. While imitation learning from these trajectories improves sim-to-real transfer, it does not explicitly consider semantic factors such as material and shape properties and still struggles under severe occlusion. 
In contrast to these approaches, our method leverages zero-shot VLM reasoning for spatial understanding and evaluates candidate retrieval directions using VLM-derived scores rather than assuming that a strictly collision-free extraction path is always available.

\subsection{Vision-Language Models for Robotic Manipulation}

In robotic manipulation, VLMs have been used for open-vocabulary grasping of language-specified targets~\cite{tang2025affordgrasp} and point-based trajectory generation~\cite{deitke2025molmo,team2025gemini}. Further studies have shown that VLMs can provide semantic priors beyond object recognition by inferring material properties~\cite{gao2024physically,zhai2024physical} and spatial, contact, or support relationships among objects~\cite{chen2024spatialvlm,song2025robospatial}. A related line of work uses such VLM-based reasoning for planning in the sense-plan-act pipeline for grasping. Methods such as ThinkGrasp~\cite{qian2024thinkgrasp} and FreeGrasp~\cite{jiao2025free} construct object-level scene graphs and derive grasp sequences by identifying which surrounding objects should be removed to make the target graspable. Complementary to these works, our method extends VLM reasoning to disturbance-aware post-grasp retrieval planning, a still underexplored stage after the target has been grasped. 

\subsection{Active Perception for Scene Understanding}

Active perception addresses partial observability by selecting viewpoints that are expected to improve the current scene estimate. Next-best-view methods commonly quantify this utility using scene coverage~\cite{li2025activesplat} or reconstruction uncertainty~\cite{jiang2024fisherrf}. In occupancy-based volumetric mapping~\cite{thrun2002probabilistic}, candidate viewpoints have been scored by counting unknown voxels~\cite{breyer2022closed, jin2025activegs} or assigning voxel-wise weights based on visibility and proximity to object surfaces~\cite{isler2016information}. Our method further incorporates observation history by penalizing regions that were predicted to be observable but remained unresolved. Moreover, beyond geometric reconstruction, we select an informative subset of the acquired views for VLM reasoning and aggregate the resulting per-view predictions into a 3D retrieval-direction field, coupling active perception with semantic retrieval planning.

\section{Method}

\begin{figure*}[t]
  \centering
  \includegraphics[width=0.95\linewidth]{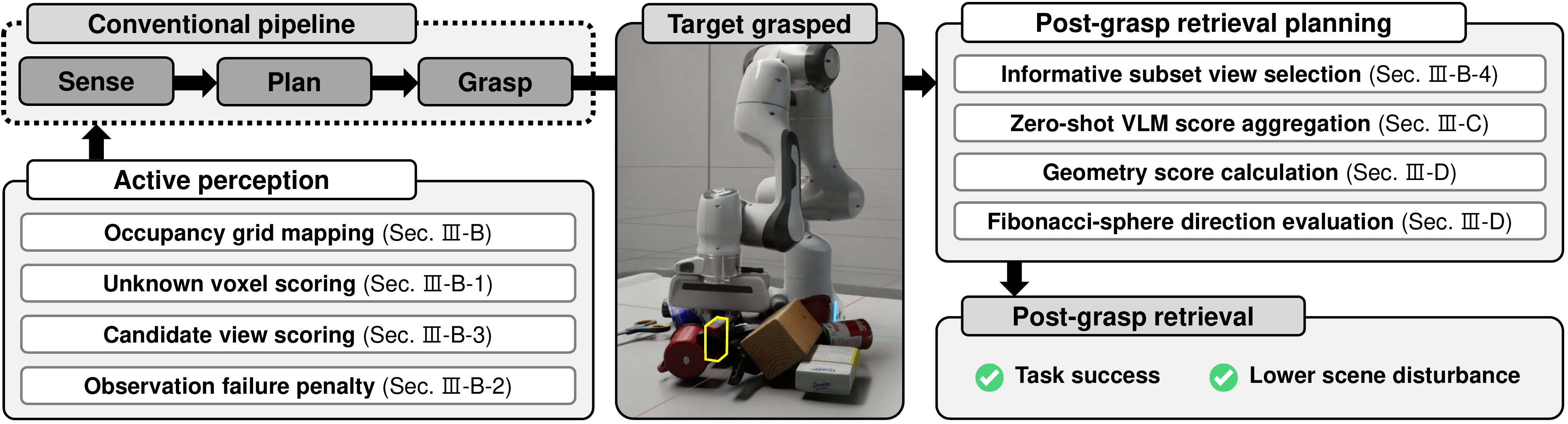}
  % \fbox{\rule{0pt}{0.3\columnwidth} \rule{1.0\columnwidth}{0pt}}
  \caption{Overview of our method. We extend the conventional sense-plan-grasp pipeline with active perception and post-grasp retrieval planning, combining VLM spatial reasoning with TSDF-based geometric clearance to select a safe 3D extraction direction.}
  \label{fig:fig2}
  \vspace{-6mm}
\end{figure*}

\subsection{Overview}

\figref{fig:fig2} illustrates the overall pipeline of our method. The robot incrementally builds a voxel-based representation from RGB-D observations and actively selects informative viewpoints from predefined viewpoint candidates. Using the acquired images, a VLM performs semantic retrieval reasoning and predicts 2D directional scores that reflect how suitable each image-plane direction is for extracting the target. The resulting VLM scores are lifted to candidate 3D retrieval directions and fused with geometric clearance scores to determine the final retrieval direction.

\subsection{Voxel-based Active Perception}

Following standard occupancy grid mapping \cite{thrun2002probabilistic}, we represent the region of interest as a voxel grid and maintain an occupancy log-odds value \(L_i\) for each voxel. The map is updated from RGB-D observations by adding occupied evidence \(+L_{\mathrm{hit}}\) to ray endpoints and free-space evidence \(-L_{\mathrm{free}}\) to traversed voxels. Each voxel is then discretized into an occupancy state \(g_i \in \{-1,0,1\}\) with occupancy threshold \(\tau_{\mathrm{occ}}\), corresponding to free, unknown, and occupied space:

{\small
\begin{equation}
g_i =
\begin{cases}
1, & L_i \ge \tau_{\mathrm{occ}}, \\
-1, & L_i < 0, \\
0, & \text{otherwise}.
\end{cases}
\end{equation}
}

\subsubsection{Unknown voxel scoring}
\begin{figure*}[t]
  \centering
  \includegraphics[width=0.92\linewidth]{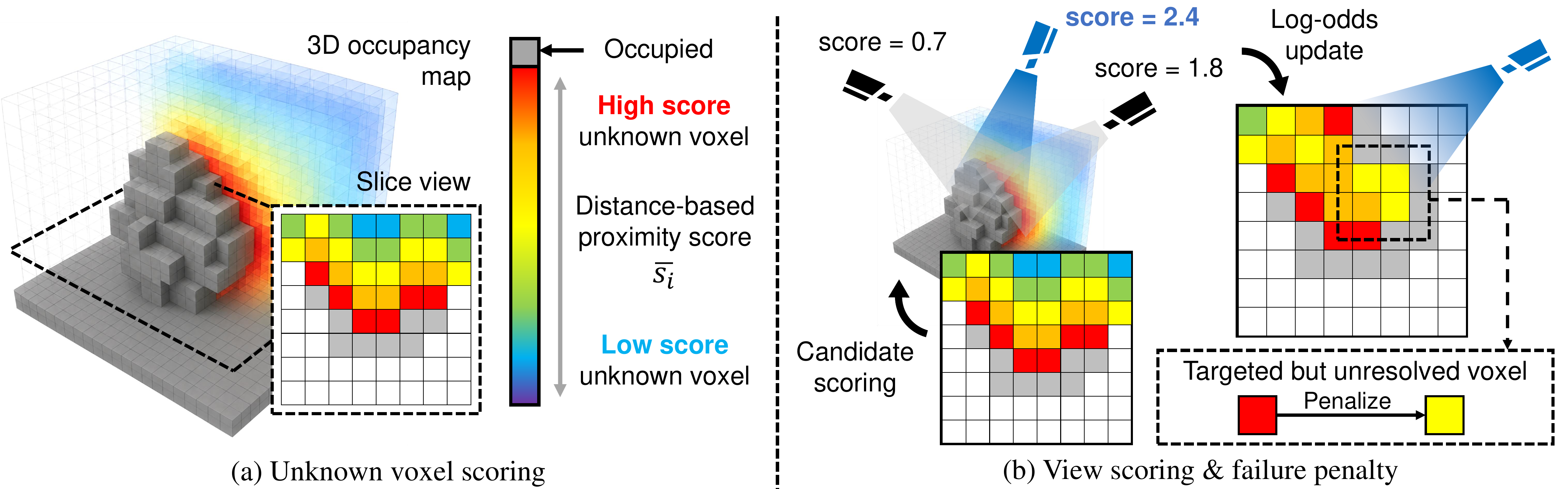}
  % \fbox{\rule{0pt}{0.5\columnwidth} \rule{1.0\columnwidth}{0pt}}
  \caption{Voxel-based active perception. (a) Unknown voxel scoring assigns higher scores to unknown voxels close to the observed occupied surface and lower scores to distant unknown regions, visualized from \textcolor{red}{red} to \textcolor{blue}{blue}. (b) Candidate viewpoints are scored by the expected scores of visible unknown voxels. If a targeted voxel remains unresolved after observation, an observation-failure penalty reduces its score, as illustrated by the \textcolor{red}{red} voxel being downgraded to \textcolor{Dandelion}{yellow}, preventing repeated selection of uninformative views.}
  \label{fig:fig3}
  \vspace{-4mm}
\end{figure*}

Several studies have evaluated candidate viewpoints using the number of hidden or unexplored voxels expected to be observed from each view \cite{breyer2022closed, jin2025activegs}. However, treating all voxels with a uniform contribution can be suboptimal, since unseen regions near the object are generally more informative than distant unexplored space. Similar to the proximity-based weighting in \cite{isler2016information}, we prioritize unknown voxels close to the currently observed occupied surface, as illustrated in \figref{fig:fig3} (a). Let \(d_i\) be the Euclidean distance to the nearest occupied voxel. We convert this into a normalized proximity score:

{\small
\begin{equation}
\bar{s}_i =
\mathrm{clip}\!\left(
1 - \frac{d_i - d_{\min}}{d_{\max} - d_{\min}},
\,0,\,1
\right).
\end{equation}
}

\begin{figure}[ht]
  \centering
  \includegraphics[width=1\linewidth]{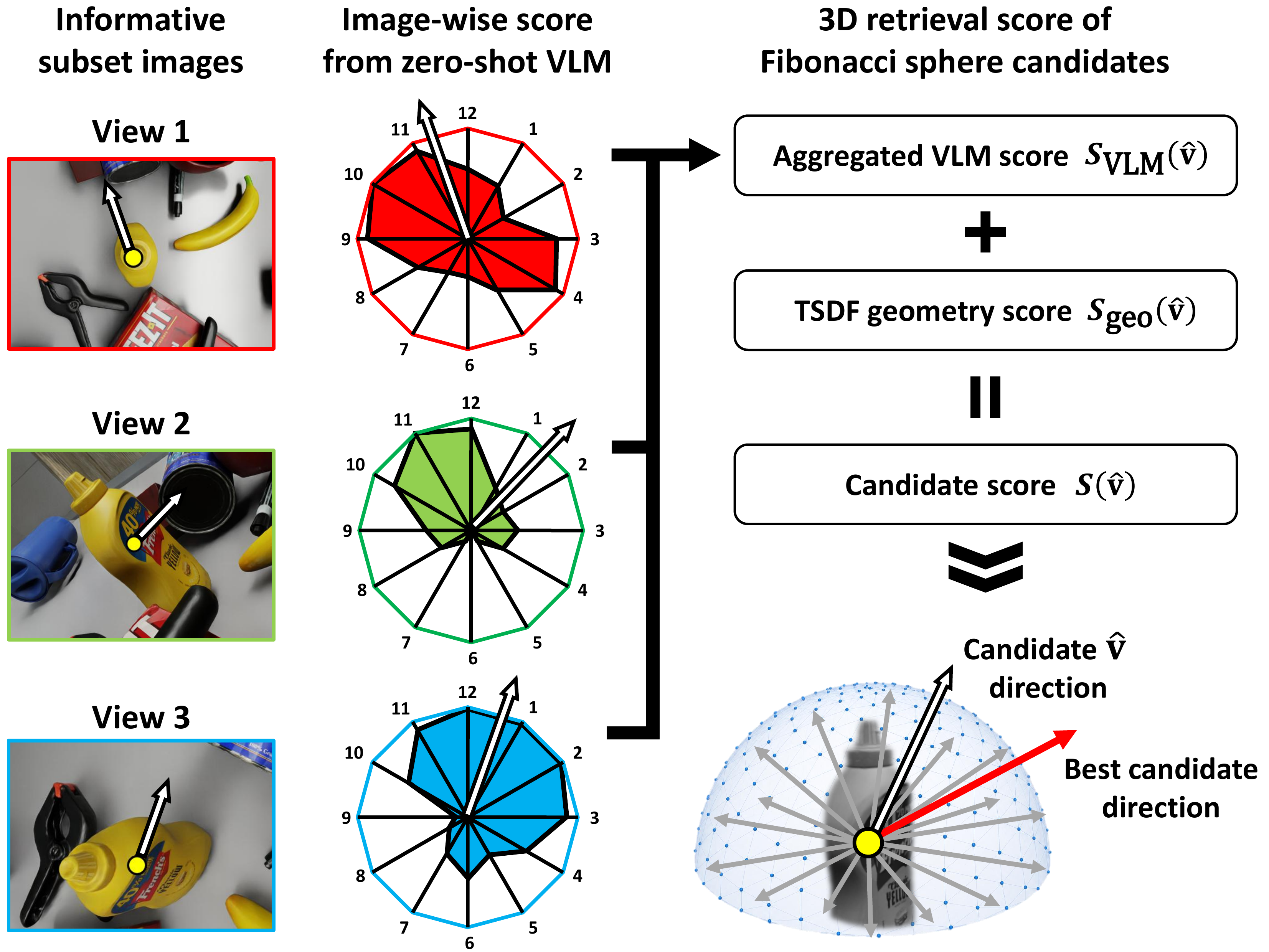}
  % \fbox{\rule{0pt}{0.4\columnwidth} \rule{1.0\columnwidth}{0pt}}
  \caption{Multi-view VLM-guided retrieval direction scoring. Each 3D candidate direction on the Fibonacci sphere is projected onto selected views, corresponding to the three white arrows. Its per-view scores are obtained by interpolating the VLM directional scores, aggregated across views, and combined with the geometry score.}
  \label{fig:fig4}
  \vspace{-6mm}
\end{figure}

\subsubsection{Failure penalty for targeted voxel}
A high-scoring unknown voxel may remain unresolved even after the robot moves to a viewpoint selected to observe it, due to occlusion and depth-sensing failure. If such voxels are repeatedly assigned high scores, the active view selection can become biased toward regions that are difficult to resolve, reducing exploration efficiency and robustness. To avoid this, we maintain a penalty factor $\alpha_i \in [0,1]$ for each unknown voxel starting from $\alpha_{init}=1$ and define the final voxel score as $s_i = \alpha_i \bar{s}_i$, as illustrated in \figref{fig:fig3} (b).

Before executing a selected viewpoint, we record the unknown voxels that are expected to be visible from that viewpoint. For each targeted voxel, we also compute an image-center weight \(w_i \in [0,1]\), where \(w_i=1\) indicates that the voxel projects at the image center and \(w_i\) decreases toward the image boundary. After the map is updated from the reached camera pose, if a targeted voxel remains unknown, we update its penalty factor as $\alpha_i \leftarrow (1 - \beta w_i) \alpha_i$, where $\beta \in [0,1]$ is a fixed penalty strength that controls the maximum score reduction for an unresolved targeted voxel. Thus, voxels that were expected to be clearly observed near the image center receive a stronger penalty when they remain unresolved, while voxels near the image boundary are penalized less aggressively.

\subsubsection{View scoring}
Let \(c\) denote a candidate camera pose from a predefined candidate set \(\mathcal{C}\), whose poses are sampled to cover the region of interest. For each candidate, we define a viewpoint score by accumulating the distance-weighted scores of unknown voxels expected to be observed as

{\small
\begin{equation}
S(c) =
\sum_{i}
m_i(c)\,
\frac{s_i}{l_i(c) + \epsilon},
\end{equation}
}
where \(m_i(c) \in \{0,1\}\) indicates whether voxel \(i\) is expected to be visible and unknown from \(c\), \(l_i(c)\) is the distance from the camera to the voxel, and \(\epsilon\) is a small constant. The distance term favors closer observations, which are typically more reliable for sensing. The next viewpoint is selected as

{\small
\begin{equation}
c^\star = \argmax_{c \in \mathcal{C} \setminus \mathcal{C}_{\mathrm{used}}} S(c).
\end{equation}
}

\subsubsection{View subset selection}
After obtaining \(N\) views, we select a compact subset of \(K\) informative views as input for the VLM. Let \(\{\mathbf{p}_\ell\}_{\ell=1}^{L}\) be sampled points on the target object. For each view \(m\), we denote by \(w_\ell(m)\in[0,1]\) the image-center weight of sample \(\ell\), and by \(o_\ell(m)\in\{0,1\}\) whether the sample is occluded according to the observed depth. Let \(q(m)=\frac{1}{L}\sum_{\ell=1}^{L}(w_\ell(m)-o_\ell(m))\) as a view quality score, and we then select the subset by balancing this quality score with viewpoint diversity:

{\small
\begin{equation}
\mathcal{S}^{\star}
=
\argmax_{\mathcal{S} \subset \mathcal{V}, |\mathcal{S}|=K}
\left[
\sum_{m \in \mathcal{S}} q(m)
-
\lambda_{\mathrm{sim}}
\sum_{\substack{m,n \in \mathcal{S}\\ m<n}}
\max(0, \mathbf{r}_m^\top \mathbf{r}_n)
\right].
\end{equation}
}

Here, \(\mathcal{V}\) is the set of acquired candidate views and \(\mathbf{r}_m\) is the normalized camera-to-target ray. This objective favors views where the target is clearly visible and centered, while discouraging redundant viewing directions.

\subsection{VLM-guided 3D Reasoning}

Although VLMs can provide useful spatial reasoning cues from images, directly using their point-level outputs for robotic manipulation is difficult due to depth ambiguity and multi-view inconsistency. To mitigate these issues, we reframe VLM-based retrieval reasoning as a 3D direction selection problem. For each view, the VLM predicts directional scores over 12 clockwise directions $\mathbf{q}^{k} \in [0,1]^{12}$ on the image plane. During this process, we use a structured spatial reasoning prompt that guides the VLM to consider object properties and spatial relationships before assigning directional scores.

We first sample a set of candidate 3D unit directions $\mathcal{V}_{\mathrm{fib}}$ from a Fibonacci sphere. Given a 3D grasp point $\mathbf{x}$ and a candidate direction $\hat{\mathbf{v}} \in \mathcal{V}_{\mathrm{fib}}$, we compute the image-plane displacement induced by moving a fixed step $\rho$ in each view:

{\small
\begin{equation}
(\Delta x_k, \Delta y_k) =
\Pi_k(\mathbf{x} + \rho \hat{\mathbf{v}}) - \Pi_k(\mathbf{x})
\end{equation}
}
where $\Pi_k(\cdot)$ is the camera projection function of view $k$. A view-specific 2D directional score $r_k(\hat{\mathbf{v}})$ can be obtained by interpolating the neighboring clock-direction scores from the 2D direction of the projection $\phi_k = \operatorname{atan2}(-\Delta y_k, \Delta x_k)$, as shown in \figref{fig:fig4}.

The projected displacement length reflects how strongly the 3D direction is expressed in the image plane of each view. A direction that is nearly orthogonal to the image plane produces only a short projected displacement, making its 2D direction unreliable in that view. We therefore aggregate the image-wise scores using projection-based reliability weights:

{\small
\begin{equation}
w_k(\hat{\mathbf{v}}) =
\left(\sqrt{\Delta x_k^2 + \Delta y_k^2}\right)^{\gamma},
\quad
S_{\mathrm{VLM}}(\hat{\mathbf{v}})=
\frac{
\sum_k w_k(\hat{\mathbf{v}}) r_k(\hat{\mathbf{v}})
}{
\sum_k w_k(\hat{\mathbf{v}}) + \epsilon
}.
\end{equation}
}

\begin{table*}[ht]
\centering

\caption{Quantitative comparison between baseline methods and ours for
post-grasp retrieval in simulated cluttered scenes. Best results are
highlighted in \textbf{bold}, and second-best results are
\underline{underlined}.}
\label{tab:tab1}

{%
\renewcommand{\arraystretch}{1.0}
\renewcommand{\multirowsetup}{\centering}
\setlength{\arrayrulewidth}{0.45pt}

\resizebox{0.97\textwidth}{!}{%
{\large
\begin{tabular}{c|c|c|ccc|ccc}

\toprule[1.5pt]

\multirow[c]{2}{*}{\makecell[c]{Method\\type}}
&
\multirow[c]{2}{*}{\makecell[c]{Method\\name}}
&
\multirow[c]{2}{*}{\makecell[c]{Execution\\success rate $\uparrow$}}
&
\multicolumn{3}{c|}{All scenes (30 scenes, 270 trials)}
&
\multicolumn{3}{c}{Ours-success subset (252 trials)}
\\

\hhline{~|~|~|---|---}

&
&
&
\makecell[c]{Affected\\object count $\downarrow$}
&
\makecell[c]{Translation\\difference $\downarrow$ (cm)}
&
\makecell[c]{Rotation\\difference $\downarrow$ (deg)}
&
\makecell[c]{Affected\\object count $\downarrow$}
&
\makecell[c]{Translation\\difference $\downarrow$ (cm)}
&
\makecell[c]{Rotation\\difference $\downarrow$ (deg)}
\\

\midrule[0.7pt]

% --------------------------------------------------------------------
\multirow[c]{2}{*}{Heuristic}
&
Vertical
&
\underline{96.2\%}
&
\underline{2.429}
&
4.70
&
43.12
&
\underline{2.432}
&
4.46
&
41.62
\\

&
Inverse Z-axis
&
93.9\%
&
2.951
&
6.03
&
50.71
&
2.953
&
5.90
&
49.18
\\

\midrule[0.55pt]

% --------------------------------------------------------------------
\multirow[c]{4}{*}{\makecell[c]{Planning with \\reconstruction}}
&
RRT-C w/o target
&
84.6\%
&
4.018
&
18.50
&
107.42
&
4.066
&
18.11
&
104.59
\\

&
RRT-C with target
&
54.7\%
&
3.667
&
12.74
&
77.22
&
3.679
&
12.31
&
76.47
\\

\cmidrule(l{3pt}r{3pt}){2-9}

&
cuRobo w/o target
&
97.3\%
&
3.548
&
9.79
&
79.63
&
3.506
&
9.29
&
77.25
\\

&
cuRobo with target
&
91.5\%
&
3.054
&
7.93
&
65.02
&
3.084
&
7.76
&
63.25
\\

\midrule[0.55pt]

% --------------------------------------------------------------------
Imitation learning
&
FetchBench
&
89.6\%
&
3.426
&
9.38
&
83.10
&
3.382
&
9.28
&
82.06
\\

\midrule[0.55pt]

% --------------------------------------------------------------------
\multirow[c]{4}{*}{\makecell[c]{Single-view VLM\\direction selection}}
&
Gemini 3.1 Pro
&
88.5\%
&
2.741
&
4.63
&
43.17
&
2.730
&
4.24
&
41.72
\\

&
Gemini Robotics 1.6-ER
&
88.1\%
&
2.480
&
6.03
&
47.69
&
2.457
&
5.90
&
46.33
\\

\cmidrule(l{3pt}r{3pt}){2-9}

&
GPT 5.4
&
87.8\%
&
2.717
&
5.17
&
50.62
&
2.686
&
4.59
&
47.95
\\

&
GPT 5.5
&
90.1\%
&
2.589
&
\underline{4.25}
&
\underline{41.84}
&
2.546
&
\textbf{3.94}
&
\textbf{39.48}
\\

\midrule[0.55pt]

% --------------------------------------------------------------------
\multirow[c]{2}{*}{\makecell[c]{Single-view VLM\\direction prediction}}
&
Molmo
&
93.5\%
&
3.102
&
4.84
&
46.91
&
3.055
&
4.64
&
45.39
\\

&
Gemini Robotics 1.6-ER
&
\textbf{97.7\%}
&
3.129
&
5.61
&
51.41
&
3.104
&
5.48
&
50.34
\\

\midrule[0.7pt]

% --------------------------------------------------------------------
\multirow[c]{2}{*}{\makecell[c]{Multi-view VLM\\direction selection}}
&
Gemini 3.1 Pro argmax
&
94.3\%
&
2.919
&
7.48
&
62.05
&
2.904
&
7.23
&
59.91
\\

&
\textbf{Ours}
&
\underline{96.2\%}
&
\textbf{2.361}
&
\textbf{4.05}
&
\textbf{40.44}
&
\textbf{2.361}
&
\underline{4.05}
&
\underline{40.44}
\\

\bottomrule[1.5pt]

\end{tabular}
}}
}

\vspace{-5mm}
\end{table*}

\subsection{3D Direction Selection from VLM and Geometry}
Although VLMs can provide semantic-aware 3D reasoning, their predictions may still hallucinate geometrically infeasible directions. To provide an explicit geometric constraint, we additionally evaluate each candidate 3D direction using geometry reconstructed from the depth observations. We first fuse the selected depth observations into a TSDF volume and extract the reconstructed surface mesh.

For each candidate direction $\hat{\mathbf{v}} \in \mathcal{V}_{\mathrm{fib}}$, we evaluate the swept volume of the target object along a set of discrete displacements $\delta_j$. Let $\mathbf{p}_m$ denote the target object points. The swept point set induced by direction $\hat{\mathbf{v}}$ is defined as

{\small
\begin{equation}
\mathbf{x}_{m,j}(\hat{\mathbf{v}})=\mathbf{p}_m+\delta_j\hat{\mathbf{v}},
\quad j=1,\ldots,J,
\quad m=1,\ldots,M.
\end{equation}
}
 
To handle non-watertight partial reconstructions, we query the unsigned distance \(D_{\mathrm{surf}}(\cdot)\) from each swept point to the reconstructed surface mesh and compute a clearance score over the entire swept point set using the lower 0.1 quantile:

{\small
\begin{equation}
c(\hat{\mathbf{v}}) =
\operatorname{Q}_{0.10}
\left(
\left\{
D_{\mathrm{surf}}\left(\mathbf{x}_{m,j}(\hat{\mathbf{v}})\right)
\right\}
\right).
\end{equation}
}

When computing \(D_{\mathrm{surf}}(\cdot)\), we exclude the target object surface from the reconstructed mesh using the target mask. Directions whose swept volume approaches surfaces yield low clearance values, while directions that remain in free space yield high clearance values. The geometry score is obtained by linearly mapping this clearance to \([0,1]\) with collision and safety thresholds \(c_{\mathrm{coll}}\) and \(c_{\mathrm{safe}}\):

{\small
\begin{equation}
S_{\mathrm{geo}}(\hat{\mathbf{v}})=
\begin{cases}
0, & c(\hat{\mathbf{v}}) \leq c_{\mathrm{coll}} \\
1, & c(\hat{\mathbf{v}}) \geq c_{\mathrm{safe}} \\
\dfrac{c(\hat{\mathbf{v}}) - c_{\mathrm{coll}}}{c_{\mathrm{safe}} - c_{\mathrm{coll}}} & \text{otherwise}.
\end{cases}
\end{equation}
}

Finally, we combine the VLM score and the geometry score for each candidate direction, and choose the direction:

{\small
\begin{equation}
S(\hat{\mathbf{v}}) =
\lambda_{\mathrm{VLM}} S_{\mathrm{VLM}}(\hat{\mathbf{v}})
+
(1-\lambda_{\mathrm{VLM}}) S_{\mathrm{geo}}(\hat{\mathbf{v}}).
\end{equation}
\begin{equation}
\hat{\mathbf{v}}^\star =
\argmax_{\hat{\mathbf{v}} \in \mathcal{V}_{\mathrm{fib}}}
S(\hat{\mathbf{v}}).
\end{equation}
}

\section{Experiment}

\begin{figure*}[t]
  \centering
  \includegraphics[width=0.97\linewidth]{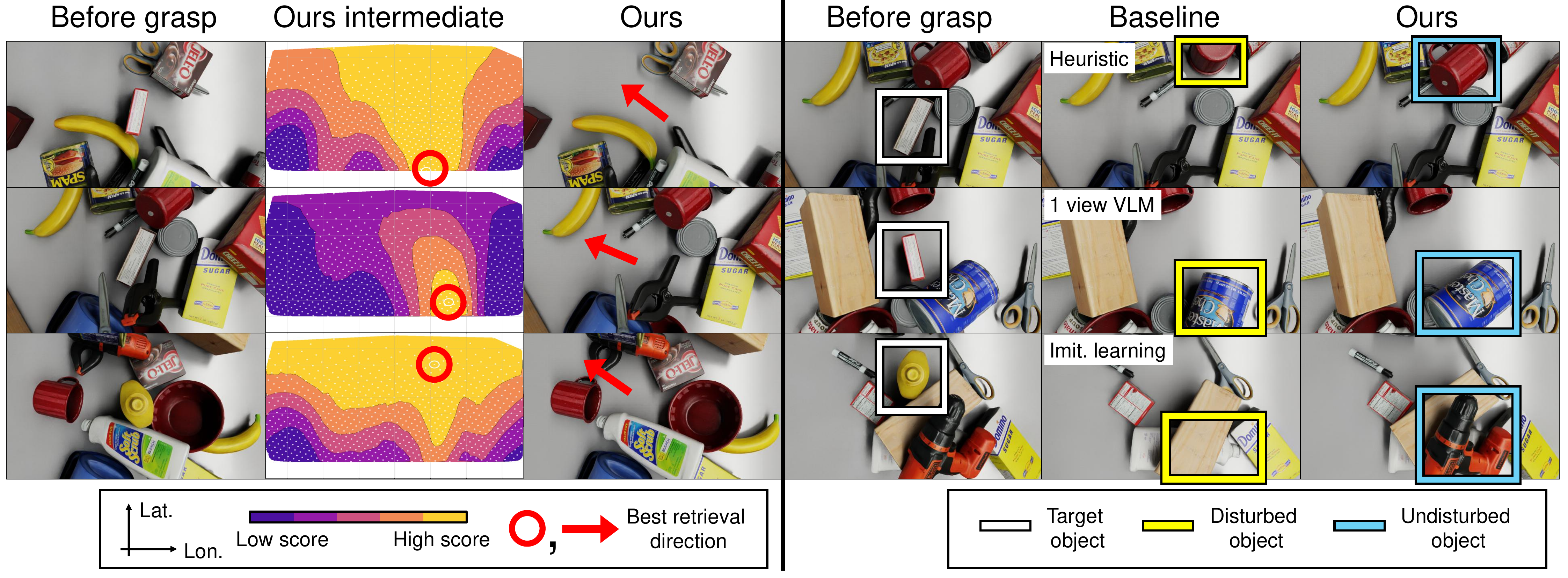}
  % \fbox{\rule{0pt}{0.5\columnwidth} \rule{1.0\columnwidth}{0pt}}
  \caption{Qualitative results. Left: The middle column shows contour maps of the scores computed over all candidate directions on the Fibonacci sphere, parameterized by latitude and longitude. Right: Heuristic, single-view VLM, and imitation learning baselines often topple, push, or rotate neighboring objects during post-grasp retrieval, whereas our method retrieves the target with less disturbance.}
  \label{fig:fig5}
\vspace{-4mm}
\end{figure*}

\begin{figure}[t]
  \centering
  \includegraphics[width=1\linewidth]{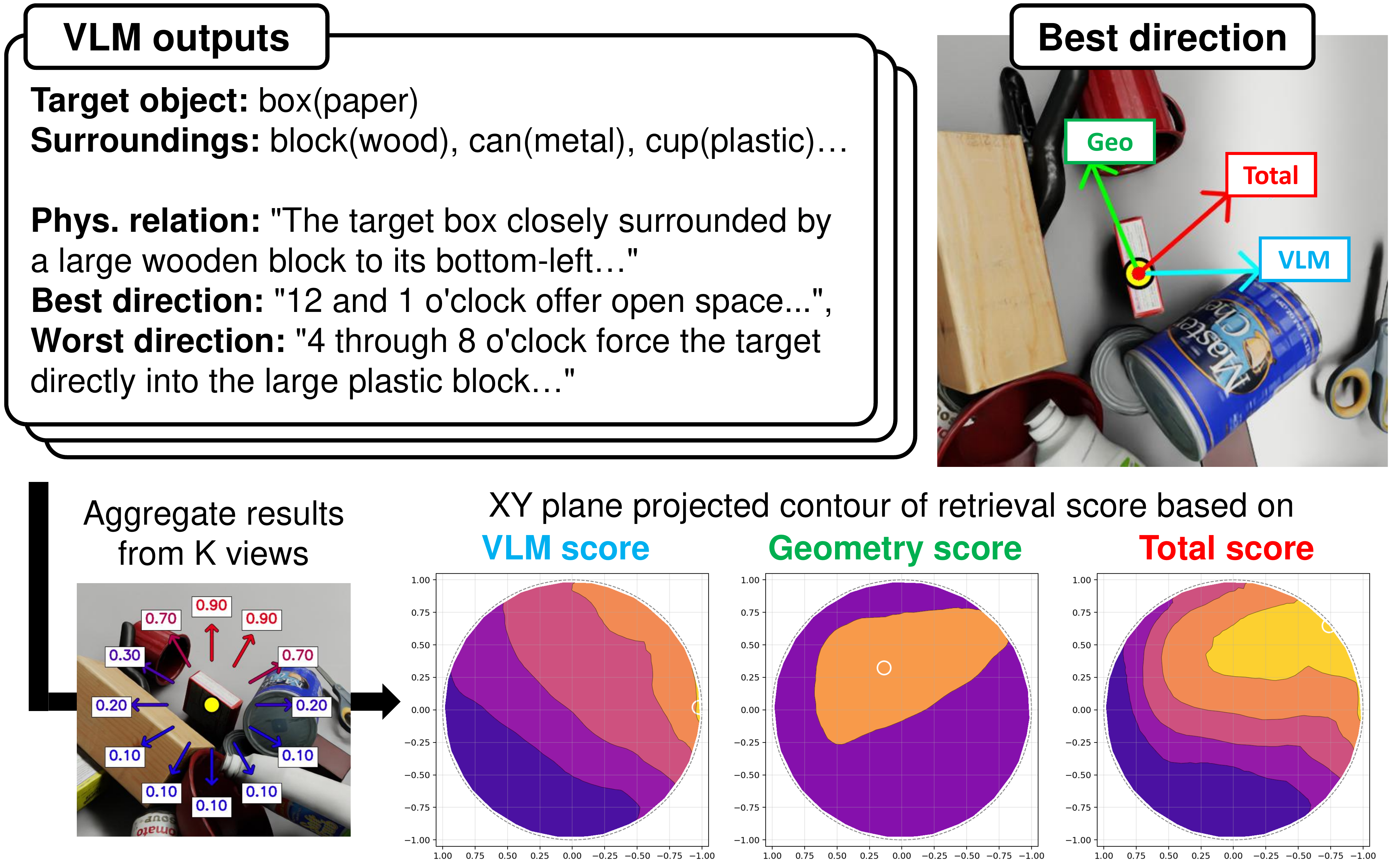}
  % \fbox{\rule{0pt}{\linewidth} \rule{0.9\linewidth}{0pt}}
  \caption{Visualization of intermediate outputs for 3D retrieval direction selection. The VLM output summarizes object, material, physical relation, and directional reasoning. The contour maps show that the two scores emphasize different aspects of retrieval, reflecting complementary semantic preferences and geometric clearance.}
  \label{fig:fig6}
\vspace{-6mm}
\end{figure}

\subsection{Experimental Setup}

\subsubsection{Baselines}
We compare against heuristic, planning-based, VLM-based, and imitation learning baselines. The heuristic baselines extract the target object either by lifting it vertically or by retracting it along the negative end-effector z-axis. The planning baselines use RRT-Connect \cite{kuffner2000rrt} and cuRobo \cite{sundaralingam2023curobo}, with scene objects represented by spheres or cuboids for collision checking. For each planner, we compare variants with and without the grasped target attached to the robot for collision checking. 

For the VLM baselines, we evaluate two formulations. The first is a direction selection baseline, where the VLM scores 12 discrete image-plane directions and selects the highest-scoring one. We consider two variants, one using a single bird's-eye-view image and the other using the same $K$ views as our method, where the highest-scoring direction among all views is selected. The second is a point prediction baseline, where the VLM is prompted to indicate an open-space point in a bird's-eye-view image toward which the target should be extracted. Single-view outputs are converted into retrieval motions by combining a fixed upward lift, while the multi-view variant executes the selected direction perpendicular to the optical axis of the corresponding view. Finally, we evaluate an imitation learning baseline for object fetching from FetchBench benchmark \cite{han2025fetchbench}.

\subsubsection{Metric}
To evaluate post-grasp retrieval, we report the execution success rate and the disturbance. Trials in which the robot fails to reach the predefined initial grasp are excluded, accounting for approximately 3\% of all attempts. A trial is considered unsuccessful if planning fails, the generated motion is infeasible, or the robot gets stuck during retrieval. In Isaac Sim~\cite{NVIDIA_Isaac_Sim}, environmental disturbance is measured from the pose changes of surrounding objects before and after retrieval. An object is counted as affected if its translation or rotation exceeds predefined thresholds $\delta_t=1\mathrm{cm}$ or $\delta_r=1^\circ$. We report the number of affected objects and the sum of translational and rotational changes of all non-target objects, averaged over successful trials.

\subsubsection{Dataset}
To fairly evaluate the environmental changes caused by different retrieval strategies, the initial grasp must be feasible in every trial, and all methods should start from the same grasp pose. To this end, we construct reproducible simulation scenes in Isaac Sim by initializing the robot arm already holding the target object at a verified grasp pose, and then spawning other objects around the target. After scene construction, we additionally reset the robot to its home pose and verify that it can approach and reach the initial grasp pose. We construct total 30 scenes using YCB objects, a predefined target object, and 9 feasible grasp poses.

\subsubsection{Implementation details}
Active perception selects $N=15$ views from 100 predefined candidates after two initial observations. The occupancy grid uses a voxel size of $0.01\,\mathrm{m}$, $\tau_{\mathrm{occ}}=1.0$, $L_{\mathrm{hit}}=2.0$, and $L_{\mathrm{free}}=0.40$. Unknown-voxel scoring uses $d_{\min}=0.02\,\mathrm{m}$, $d_{\max}=0.20\,\mathrm{m}$, and failure penalty $\beta=0.7$. For view selection, we sample $L=10$ points and select $K=4$ inputs for Gemini-3.1-Pro Preview with $\lambda_{\mathrm{sim}}=1.0$. For 3D retrieval direction selection, we sample 1000 candidate directions from the upper Fibonacci hemisphere and use $\gamma=1.5$ for projection-based view weighting. Geometry scores are evaluated at $0.01\,\mathrm{m}$ intervals up to $0.15\,\mathrm{m}$, with $c_{\mathrm{coll}}=0.01\,\mathrm{m}$, $c_{\mathrm{safe}}=0.10\,\mathrm{m}$, and $\lambda_{\mathrm{VLM}}=0.5$. The selected retrieval direction is first executed as a straight line motion. After the object is decluttered, the robot transports the grasped object to a predefined destination using cuRobo planning, with the target object attached.

We use structured prompts that guide the VLM to reason about target properties, spatial relations, and potential scene disturbance before producing directional scores. Point prediction baselines output a pixel coordinate toward open space. The exact prompts will be released with the code.

\subsection{Simulation Experiment}

Table \ref{tab:tab1} reports the simulation results. In addition to evaluating all trials, we report an \textit{Ours-success subset}, where metrics are computed on the subset of trials in which our method successfully completes retrieval, so that the comparison is not affected by the trials excluded due to failures of our method. The results are consistent across both settings.

The planning-based baselines reveal the trade-off between collision-aware planning and execution feasibility. When the grasped target is attached to the robot for collision checking, both RRT-Connect and cuRobo reduce disturbance compared with their robot-only variants, but their execution success rates decrease because planning becomes more constrained. This effect is especially severe for RRT-Connect, which is sensitive to initial contacts and conservative object approximations. The imitation learning baseline, FetchBench, achieves reasonable execution success, but induces larger object displacements, suggesting that a policy trained on a different dataset does not consistently generalize.

The single-view VLM baselines show consistent limitations across different models, indicating that single-view reasoning is insufficient. Direction selection variants can reason about open space from the image, but they are vulnerable to hallucination, occasionally leading to directions that become stuck and resulting in low execution success rates. Point prediction variants produce larger affected object counts because their outputs often point toward salient nearby objects rather than free extraction directions. Moreover, simply selecting the highest-scoring direction among multiple views further increases disturbance, indicating that multi-view information alone is insufficient, and that the per-view predictions must be properly aggregated into a 3D direction field.

In contrast, our method achieves a favorable balance between execution success and scene disturbance. By aggregating directional cues from multiple views, our method is more robust to view-level ambiguity and hallucination, resulting in high execution success while reducing the number of affected objects and the translational and rotational disturbance of surrounding objects. Although vertical lifting is often assumed to be a safe retrieval strategy, it can significantly disturb objects resting on or leaning against the target. Our method can instead select directions toward open space, including horizontal sliding motions when appropriate, thereby reducing unnecessary scene disturbance.

Fig.~\ref{fig:fig5} shows qualitative examples consistent with these trends. In contrast to baselines pushing, toppling, or rotating nearby objects, our method selects retrieval directions that move the target toward less constrained space, reducing unintended disturbance to neighboring objects. Fig.~\ref{fig:fig6} further shows that the VLM score reflects semantic preferences from object, material, and relation reasoning, while the geometry score reflects low-level clearance, and their fusion yields a direction that is both semantically reasonable and geometrically feasible.

\begin{table}[t]
\centering

\caption{Quantitative comparison in real-world cluttered scenes. Metrics are computed over all executed trials, excluding planning failures. For ArUco translation, parentheses report results on trials successfully completed by all methods.}
\label{tab:tab2}

{%
\renewcommand{\arraystretch}{1.2}
\renewcommand{\multirowsetup}{\centering}
\setlength{\arrayrulewidth}{0.45pt}

\resizebox{\columnwidth}{!}{%
{\large
\begin{tabular}{c|c|c|c|c|cc|c}

\toprule[1.5pt]

\multirow[c]{2}{*}{\makecell[c]{Method\\type}}
&
\multirow[c]{2}{*}{\makecell[c]{Method\\name}}
&
\multirow[c]{2}{*}{\makecell[c]{Execution\\success $\uparrow$}}
&
\multirow[c]{2}{*}{\makecell[c]{Stuck\\failure}}
&
\multirow[c]{2}{*}{\makecell[c]{Affected\\object count $\downarrow$}}
&
\multicolumn{2}{c|}{Critical violations $\downarrow$}
&
\multirow[c]{2}{*}{\makecell[c]{ArUco\\trans. $\downarrow$ (cm)}}
\\

\hhline{~|~|~|~|~|--|~}

&
&
&
&
&
Material
&
Shape
&
\\

\midrule[0.7pt]

% --------------------------------------------------------------------
Heuristic
&
Vertical
&
6/10
&
4/4
&
1.30
&
0.00
&
0.40
&
8.02 (7.66)
\\

\midrule[0.55pt]

% --------------------------------------------------------------------
Planning
&
RRT-C
&
6/10
&
3/4
&
1.78
&
0.00
&
0.66
&
9.22 (10.14)
\\

\midrule[0.55pt]

% --------------------------------------------------------------------
1-view VLM
&
GPT 5.5
&
10/10
&
\textbf{--}
&
1.80
&
0.20
&
0.90
&
17.50 (22.57)
\\

\midrule[0.55pt]

% --------------------------------------------------------------------
\multirow[c]{3}{*}{\textbf{Ours}}

&
Geo only
&
8/10
&
2/2
&
1.90
&
0.10
&
1.00
&
8.60 (10.67)
\\

&
VLM only
&
10/10
&
--
&
2.20
&
0.10
&
1.00
&
11.24 (9.94)
\\

&
\textbf{Full}
&
\textbf{10/10}
&
\textbf{--}
&
\textbf{1.40}
&
\textbf{0.00}
&
\textbf{0.50}
&
\textbf{9.39 (8.80)}
\\

\bottomrule[1.5pt]

\end{tabular}
}}
}

\vspace{-2mm}
\end{table}

\begin{figure}[t]
  \centering
  \includegraphics[width=1\linewidth]{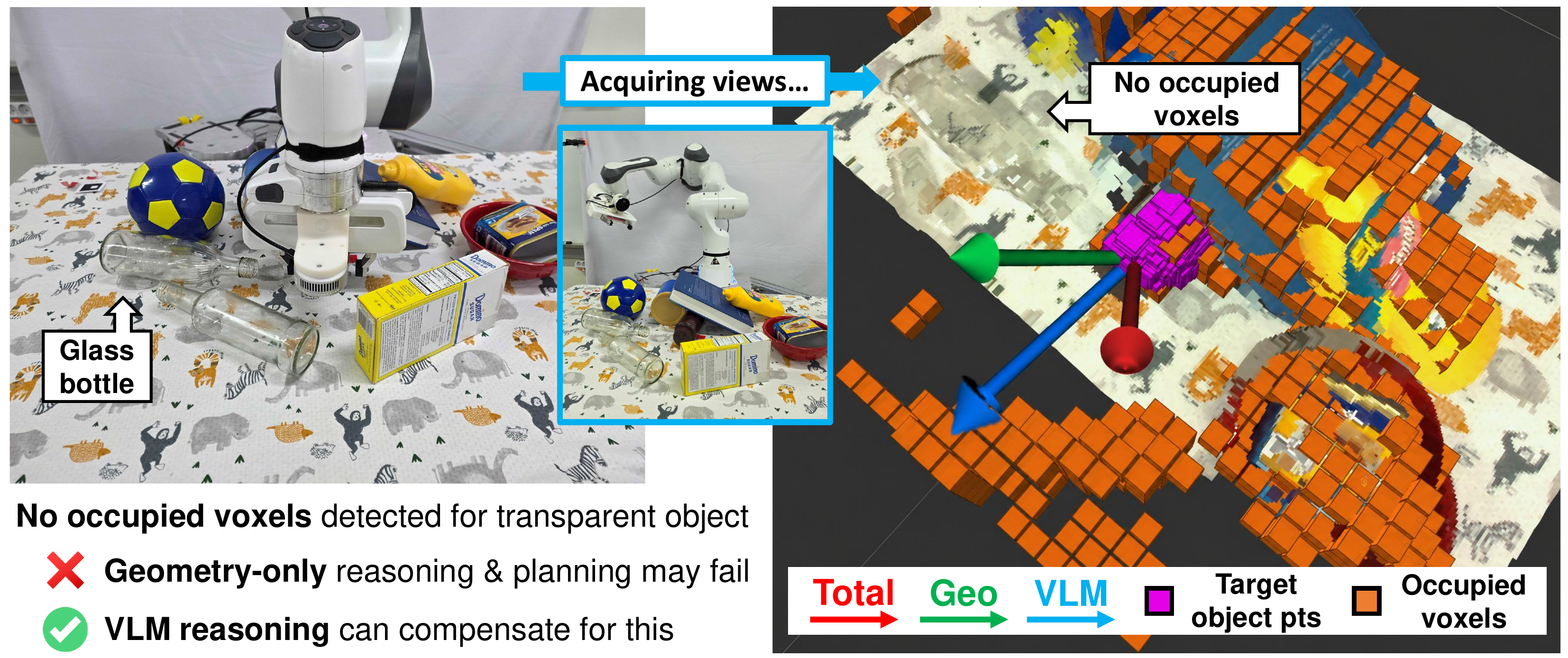}
  % \fbox{\rule{0pt}{\linewidth} \rule{0.9\linewidth}{0pt}}
  \caption{Qualitative results for real-world scenes. The arrows indicate the best retrieval direction according to each score. For a transparent object with missing occupied voxels, the VLM compensates for incomplete geometry and selects a suitable direction.}
  \label{fig:fig7}
\vspace{-6mm}
\end{figure}

\subsection{Real-world Experiment}
We further evaluate our method on a real robot setup using a Franka Emika Panda arm and an Intel RealSense L515 RGB-D camera. All methods are evaluated on the same 10 scenes, and since ground truth object poses are not available, we estimate pose changes of objects indirectly using ArUco markers. These scenes are designed to capture critical failures that are not fully reflected by disturbance metrics, including interactions with fragile objects, rolling objects, and targets pressed down by a heavy object. We additionally report a stuck failure column as the number of retrieval failures caused by the heavy object over the target. The material and shape violation columns report the average number of contacts with fragile and rolling objects.

Although the metrics may be affected by pose estimation errors and limited reproducibility, Table \ref{tab:tab2} shows consistent results in real-world scenes. The vertical heuristic frequently gets stuck when the target is pressed by heavier objects, highlighting the importance of semantic reasoning in post-grasp retrieval. The planning baseline is also brittle, as depth noise and incomplete reconstruction make collision checking unreliable and often lead to infeasible motions. Single-view VLM baselines remain sensitive to occlusion and depth ambiguity. Ablations and Fig.~\ref{fig:fig7} further highlight the importance of combining semantic and geometric reasoning. The geometry-only variant can select directions with larger clearance, but it is susceptible to noise such as depth errors caused by transparent objects. In contrast, our full method maintains reliable retrieval with fewer critical violations by jointly considering semantic risks and geometric feasibility, for example, by selecting a lateral sliding motion when the target is pressed beneath a heavy object. 

\begin{table}[t]
\centering

\caption{Ablation on geometry completeness.}
\label{tab:tab3}

{%
\renewcommand{\arraystretch}{1.2}
\renewcommand{\multirowsetup}{\centering}
\setlength{\arrayrulewidth}{0.45pt}

\resizebox{\columnwidth}{!}{%
{\large
\begin{tabular}{c|c|c|c|c|c}

\toprule[1.5pt]

\makecell[c]{Method\\type}
&
\makecell[c]{View count\\for geometry}
&
\makecell[c]{Execution\\success rate $\uparrow$}
&
\makecell[c]{Affected\\object count $\downarrow$}
&
\makecell[c]{Translation\\diff. $\downarrow$ (cm)}
&
\makecell[c]{Rotation\\diff. $\downarrow$ (deg)}
\\

\midrule[0.7pt]

% --------------------------------------------------------------------
\multirow[c]{3}{*}{\makecell[c]{cuRobo\\planning}}
&
1 view
&
95.0\%
&
3.543
&
9.171
&
77.03
\\

&
4 views
&
93.3\%
&
3.087
&
7.934
&
65.09
\\

&
15 views
&
91.5\%
&
3.054
&
7.928
&
65.02
\\

\midrule[0.55pt]

% --------------------------------------------------------------------
\multirow[c]{4}{*}{\textbf{Ours}}
&
VLM only
&
88.5\%
&
2.461
&
5.026
&
48.47
\\

&
1 view
&
94.7\%
&
2.274
&
4.748
&
49.73
\\

&
\textbf{4 views}
&
\textbf{96.2\%}
&
\textbf{2.361}
&
\textbf{4.050}
&
\textbf{40.44}
\\

&
15 views
&
93.5\%
&
2.204
&
3.660
&
35.58
\\

\bottomrule[1.5pt]

\end{tabular}
}}
}

\vspace{-2mm}
\end{table}
\begin{table}[t]
\centering

\caption{Ablation on the number of VLM input views.}
\label{tab:tab4}

{%
\renewcommand{\arraystretch}{1.2}
\renewcommand{\multirowsetup}{\centering}
\setlength{\arrayrulewidth}{0.45pt}

\resizebox{\columnwidth}{!}{%
{\large
\begin{tabular}{c|c|c|c|c|c}

\toprule[1.5pt]

\makecell[c]{Method\\type}
&
\makecell[c]{Number of\\VLM inputs}
&
\makecell[c]{Execution\\success rate $\uparrow$}
&
\makecell[c]{Affected\\object count $\downarrow$}
&
\makecell[c]{Translation\\diff. $\downarrow$ (cm)}
&
\makecell[c]{Rotation\\diff. $\downarrow$ (deg)}
\\

\midrule[0.7pt]

\multirow[c]{5}{*}{\textbf{Ours}}
&
1 view (BEV)
&
88.5\%
&
2.741
&
4.629
&
43.17
\\

&
2 views
&
96.2\%
&
3.154
&
6.375
&
58.10
\\

&
3 views
&
95.4\%
&
2.751
&
4.668
&
44.42
\\

&
\textbf{4 views}
&
\textbf{96.2\%}
&
\textbf{2.361}
&
\textbf{4.050}
&
\textbf{40.44}
\\

&
5 views
&
97.7\%
&
2.406
&
3.804
&
39.70
\\

\bottomrule[1.5pt]

\end{tabular}
}}
}

\vspace{-2mm}
\end{table}
\begin{table}[t]
\centering

\caption{Ablation on active perception and view selection.}
\label{tab:tab5}

{%
\renewcommand{\arraystretch}{1.2}
\renewcommand{\multirowsetup}{\centering}
\setlength{\arrayrulewidth}{0.45pt}

\resizebox{\columnwidth}{!}{%
{\large
\begin{tabular}{c|c|c|c|c|c}

\toprule[1.5pt]

\makecell[c]{Component}
&
\makecell[c]{Variant}
&
\makecell[c]{Execution\\success rate $\uparrow$}
&
\makecell[c]{Affected\\object count $\downarrow$}
&
\makecell[c]{Translation\\diff. $\downarrow$ (cm)}
&
\makecell[c]{Rotation\\diff. $\downarrow$ (deg)}
\\

\midrule[0.7pt]

% --------------------------------------------------------------------
\multirow[c]{2}{*}{\makecell[c]{Active\\perception}}
&
W/o voxel score
&
95.8\%
&
2.454
&
4.682
&
46.38
\\

&
W/o failure penalty
&
96.2\%
&
2.893
&
6.002
&
56.22
\\

\midrule[0.55pt]

% --------------------------------------------------------------------
\multirow[c]{2}{*}{\makecell[c]{View\\selection}}
&
Random selection
&
96.2\%
&
2.684
&
5.334
&
55.01
\\

&
Fixed selection
&
97.3\%
&
2.729
&
5.437
&
51.52
\\

\midrule[0.55pt]

% --------------------------------------------------------------------
\multicolumn{2}{c|}{\textbf{Full}}
&
\textbf{96.2\%}
&
\textbf{2.361}
&
\textbf{4.050}
&
\textbf{40.44}
\\

\bottomrule[1.5pt]

\end{tabular}
}}
}

\vspace{-5mm}
\end{table}

\subsection{Ablation Study}

Table \ref{tab:tab3} shows that both methods benefit from more complete geometry. Under sparse geometry, cuRobo induces substantially larger scene disturbance, whereas our method maintains lower absolute disturbance across all geometry settings. This suggests that the VLM-derived retrieval prior reduces dependence on complete scene reconstruction and makes direction selection less brittle under partial observations while retaining geometric clearance awareness.
Table \ref{tab:tab4} further shows that aggregating multiple VLM inputs generally improves disturbance reduction over the single-view setting. Four views provide a practical trade-off between performance and inference cost, suggesting that selecting a compact set of informative views is more effective than simply increasing the number of VLM inputs. 
Finally, Table~\ref{tab:tab5} shows that the perception stage should actively acquire and select informative views. Voxel weighting improves over simple unknown voxel counting, while the failure penalty further improves overall performance by reducing redundant views. Informative subset selection also yields lower disturbance than random or fixed selection while maintaining execution success rate.
\section{Conclusion}
In this work, we investigated post-grasp retrieval as a disturbance-aware 3D direction selection problem in cluttered scenes. By actively acquiring views and aggregating image-level VLM predictions, our framework reasons about extraction directions beyond fixed heuristics or single-view observations. The TSDF-based geometric score further grounds this semantic prior in explicit clearance information, allowing the robot to choose directions that are both meaningful and feasible. Our experiments show that this combination leads to more robust retrieval behavior with reduced unintended disturbance to surrounding objects. 
Future work will extend the framework toward more practical retrieval planning by reducing the VLM inference latency through locally served or distilled models, and by incorporating environmental constraints from shelves and bins.
\section{Acknowledgments}
The authors used AI-assisted tools in the refinement of Fig. \ref{fig:fig1} and \ref{fig:fig3}. Final verification was performed by the authors.

\balance
{
\small
\bibliographystyle{IEEEtranN} %citeauthor
\bibliography{string-short,references}
}
\newpage
\twocolumn[
  \begin{center}
    {\Large \bfseries Post-Grasp Retrieval in Cluttered Scenes \\ 
via Zero-Shot VLM-guided Spatial Reasoning and Active Perception \par}
    \vspace{0.25cm}
    {\large\bfseries Supplementary Material}
    \vspace{0.5cm}
  \end{center}
]
%------------------------------------------------------%

\begin{table*}[t]
\centering\small
\caption{Median and tail statistics of the translational disturbance for the vertical heuristic and our method.}
\label{tab:median}
\begin{tabular}{lccc}
\toprule
Scene-total translation & Vertical & Ours & Reduction \\
\midrule
mean            & 4.70 cm & 4.05 cm & 13.8\% \\
\textbf{median} & \textbf{2.55 cm} & \textbf{1.09 cm} & \textbf{57.5\%} \\
\midrule
Worst single object in a trial & Vertical & Ours & Reduction \\
\midrule
mean            & 3.26 cm & 2.60 cm & 20.3\% \\
\textbf{median} & \textbf{1.38 cm} & \textbf{0.57 cm} & \textbf{58.4\%} \\
99th percentile & 27.38 cm & 13.81 cm & 49.6\% \\
\bottomrule
\end{tabular}
\end{table*}

\begin{table*}[t]
\centering\small
\caption{Fraction of trials with severe disturbance events. Best results are in bold and second-best results are underlined.}
\label{tab:severe}
\begin{tabular}{lccccc}
\toprule
\multirow{2}{*}{Method} & \multicolumn{3}{c}{Trials with an object displaced$\downarrow$ (\%)} & \multicolumn{2}{c}{Trials with an object rotated$\downarrow$ (\%)} \\
\cmidrule(lr){2-4}\cmidrule(lr){5-6}
 & $>\!1$\,cm & $>\!5$\,cm & $>\!10$\,cm & $>\!15^\circ$ & $>\!90^\circ$ \\
\midrule
Vertical & \underline{52.8} & \underline{20.2} & \underline{7.5} & \underline{54.4} & \underline{8.3} \\
cuRobo & 78.4 & 35.3 & 9.3 & 65.7 & 11.8 \\
FetchBench & 79.4 & 29.6 & 17.9 & 65.5 & 19.3 \\
\midrule
Ours & \textbf{42.9} & \textbf{15.9} & \textbf{4.8} & \textbf{42.5} & \textbf{6.7} \\
\midrule
\multicolumn{6}{l}{\emph{Relative change of ours w.r.t.\ each baseline (\%)}} \\
\quad vs.\ Vertical & $-18.8$ & $-21.6$ & $-36.8$ & $-21.9$ & $-19.0$ \\
\quad vs.\ cuRobo & $-45.4$ & $-55.0$ & $-48.9$ & $-35.4$ & $-42.7$ \\
\quad vs.\ FetchBench & $-46.0$ & $-46.4$ & $-73.5$ & $-35.1$ & $-65.0$ \\
\bottomrule
\end{tabular}
\end{table*}

\begin{table*}[t]
\centering\small
\caption{Latency breakdown (s) of our method and the cuRobo baseline.}
\label{tab:latency}
\begin{tabular}{llcc}
\toprule
& Stage & Ours & cuRobo \\
\midrule
\multirow{4}{*}{\shortstack[l]{Shared}}
 & Next-best-view selection        & \multicolumn{2}{c}{0.30} \\
 & View motion ($15$ views)        & \multicolumn{2}{c}{5.80} \\
 & RGB-D capture                   & \multicolumn{2}{c}{0.05} \\
 & Occupancy map update            & \multicolumn{2}{c}{6.87} \\
\cmidrule(lr){2-4}
 & \emph{subtotal}                 & \multicolumn{2}{c}{\emph{13.02}} \\
\midrule
\multirow{8}{*}{\shortstack[l]{Method-\\specific}}
 & VLM inference ($K{=}4$, concurrent) & 46.63 & -- \\
 & TSDF build + geometry scoring     & 1.63  & -- \\
 & View subset selection             & 0.00  & -- \\
 & 3D aggregation + score fusion     & 0.02  & -- \\
 & Partial reconstruction            & --    & 0.17 \\
 & Collision-world build             & --    & 0.18 \\
 & Motion-gen setup + warm-up        & --    & 5.19 \\
 & Planning                          & 0.97  & 0.63 \\
\cmidrule(lr){2-4}
 & \emph{subtotal}                   & \emph{49.25} & \emph{6.17} \\
\bottomrule
\end{tabular}
\end{table*}

\begin{table*}[h]
\centering\small
\caption{Ablation on the number of scoring directions $N_q$.}
\label{tab:qk}
\begin{tabular}{cccccc}
\toprule
$N_q$ & Angular step & Succ.\ rate$\uparrow$ & Affected$\downarrow$ & Trans.$\downarrow$ (cm) & Rot.$\downarrow$ (deg) \\
\midrule
6  & $60^\circ$ & 94.3\% & 2.431 & 5.74 & 48.93 \\
12 & $30^\circ$ & \textbf{96.2\%} & \textbf{2.361} & \textbf{4.05} & \textbf{40.44} \\
18 & $20^\circ$ & 95.5\% & 2.877 & 7.16 & 54.23 \\
\bottomrule
\end{tabular}
\vspace{-4mm}
\end{table*}

\section{In-depth analysis}
\label{sec:imp_details}
\noindent \textbf{Median and tail statistics.} 
Since the per-trial disturbance is skewed by a small number of severe cases, we additionally report the median and tail statistics in Table~\ref{tab:median} as a complementary view to the mean in Table~\ref{tab:tab1}. For both the scene-total and the worst single object displacement, our method reduces the median by half, a substantially larger margin than the mean reduction in Table~\ref{tab:tab1}. The 99th percentile of the worst single object displacement is also nearly halved, indicating that our method reduces both typical and severe disturbances.

\noindent \textbf{Severe disturbance frequency.}
What matters in practice for post-grasp retrieval is how often the robot pushes a neighboring object out of place or knocks it over, rather than the average displacement itself. Table~\ref{tab:severe} reports, for each method, the fraction of successful trials in which at least one non-target object is displaced or rotated beyond a given amount. Our method consistently reduces the frequency of these events at every threshold. Relative to the vertical heuristic, roughly a third fewer trials end with an object displaced by more than $10$~cm ($-36.8\%$), and severe rotations exceeding $90^\circ$ are reduced by $19.0\%$. Against the remaining baselines the margins are considerably larger, reaching $-55.0\%$ and $-46.4\%$ in the rate of $>\!5$~cm displacements for cuRobo with the target attached and for the FetchBench imitation learning baseline, respectively.

\noindent \textbf{Latency.}
To examine the practicality of our method, we instrumented every stage of both pipelines with timers and profiled them, as summarized in Table~\ref{tab:latency}. The cuRobo baseline is the $15$-view variant with the target attached, which samples $12$ trajectory optimization seeds and $12$ graph seeds in parallel inside a single planning call.
The view acquisition stage ($13.02$~s) is shared by both pipelines, since the cuRobo baseline plans against a collision world reconstructed from the same RGB-D observations and occupancy map. Although cuRobo can also operate with fewer views, its disturbance increases further under sparse geometry, as shown in Table~\ref{tab:tab3}. The view motion time is measured in headless simulation and may be longer on real hardware, but since it is shared by both pipelines, it does not affect their relative comparison.

Among the method-specific costs, $46.63$~s ($94.7\%$) of our $49.25$~s is the VLM API call, measured as the wall-clock time with the $K{=}4$ view queries issued concurrently. All other components introduced in our method, including subset selection, TSDF-based geometry scoring, and the 3D aggregation over $1000$ candidate directions, take only $1.65$~s in total, which is less than the $5.19$~s setup and warm-up time of cuRobo. The planning time is also comparable, at $0.97$~s for ours and $0.63$~s for cuRobo.

Therefore, the main bottleneck of our pipeline is the VLM inference, which reflects the use of a hosted off-the-shelf model over the network rather than an intrinsic cost of our formulation, and can be substantially reduced by local serving or model distillation. In return, our method reduces translational and rotational disturbance by $48.9\%$ and $37.8\%$ compared with this cuRobo baseline. We consider this a reasonable trade-off for post-grasp retrieval in clutter, where a single disturbing extraction can damage fragile objects or require human intervention.

\begin{figure}[h]
\centering
\begin{minipage}{0.32\linewidth}
  \centering
  \includegraphics[width=\linewidth]{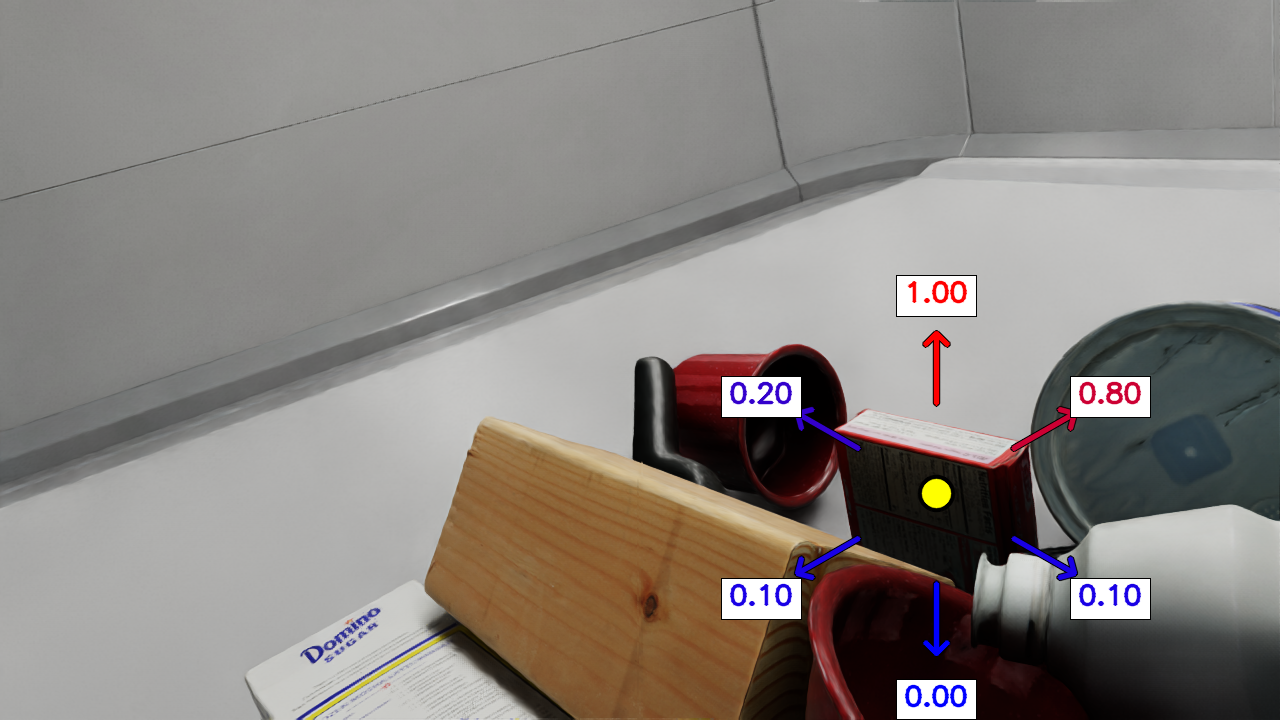}\\
  {\small (a) $N_q=6$}
\end{minipage}\hfill
\begin{minipage}{0.32\linewidth}
  \centering
  \includegraphics[width=\linewidth]{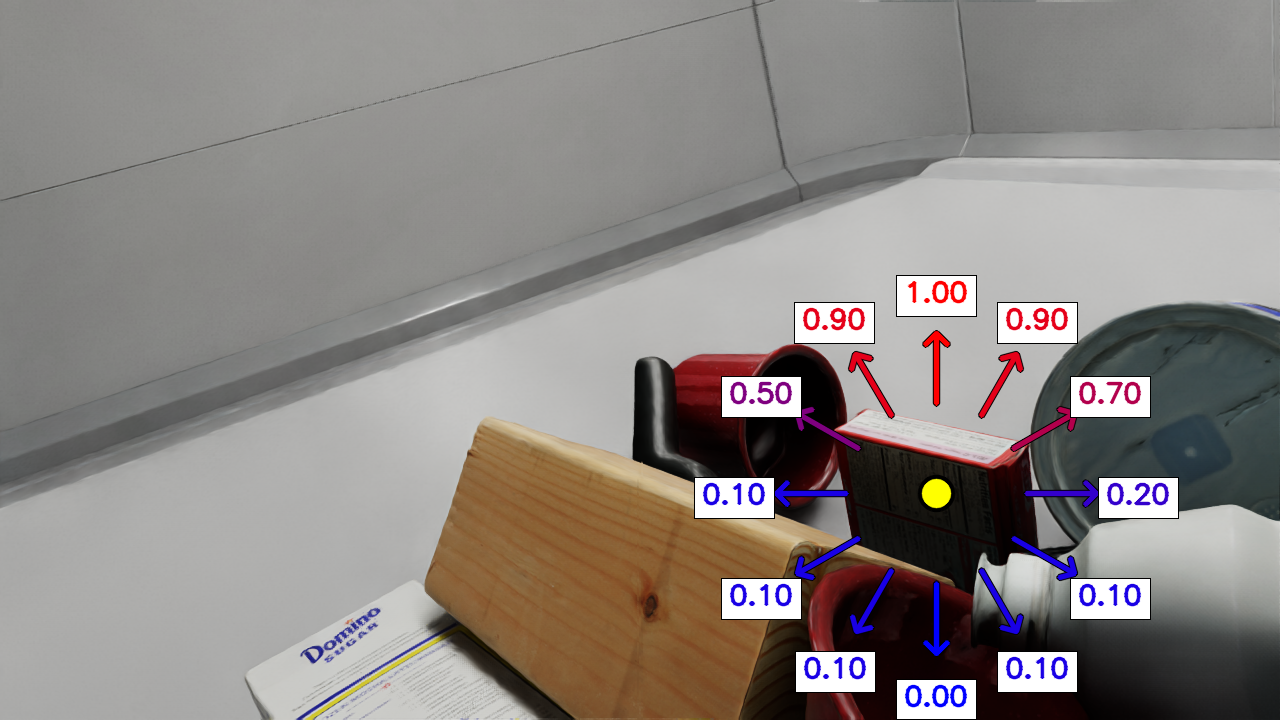}\\
  {\small (b) $N_q=12$}
\end{minipage}\hfill
\begin{minipage}{0.32\linewidth}
  \centering
  \includegraphics[width=\linewidth]{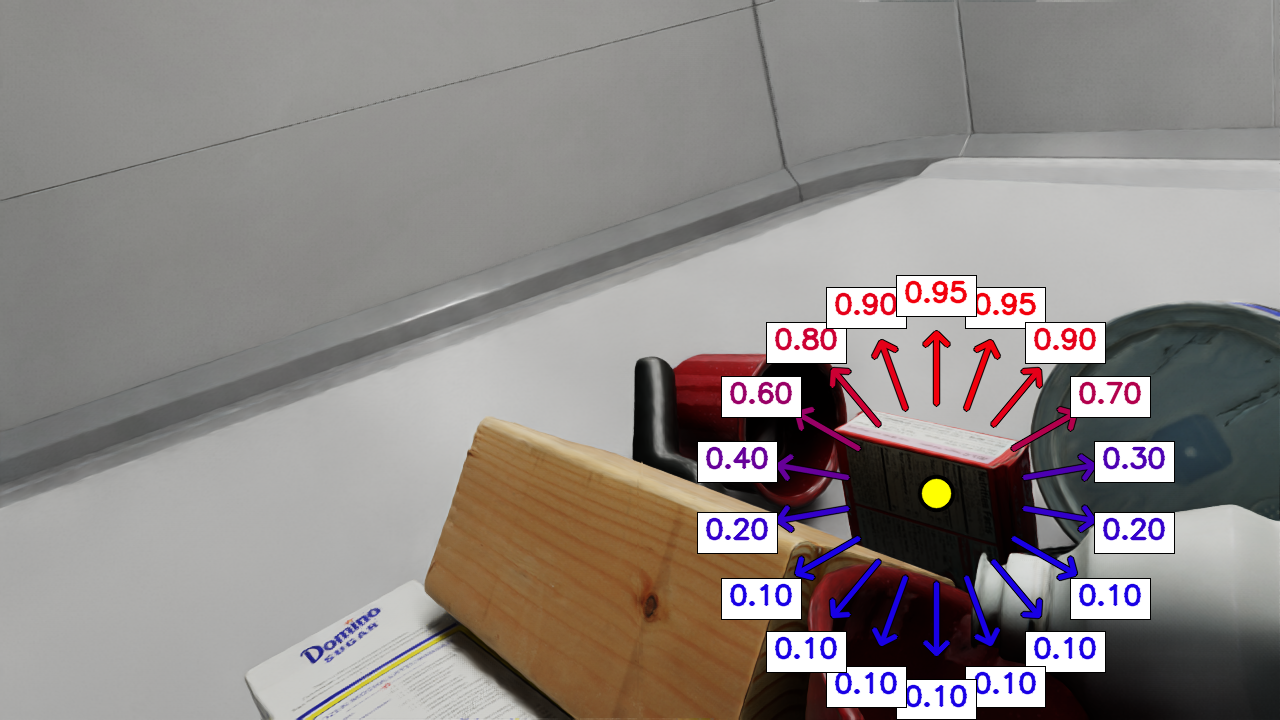}\\
  {\small (c) $N_q=18$}
\end{minipage}
\caption{Effect of the number of directions $N_q$ on the VLM input and the resulting direction scores.}
\label{fig:qk}
\vspace{-2mm}
\end{figure}

\noindent \textbf{Number of directions.}
We denote the number of directions scored by the VLM, which is the dimension of $q^k$, by $N_q$. We conducted an ablation with $N_q \in \{6, 12, 18\}$, keeping all other components and parameters fixed, as shown in Table~\ref{tab:qk}.

With too few directions ($N_q=6$), the angular resolution becomes insufficient. A candidate direction can be up to $30^\circ$ away from the nearest scored direction, so a narrow free-space opening between neighboring objects is blended with the scores of adjacent unsafe directions, as shown in Fig.~\ref{fig:qk}(a). This increases the translational and rotational disturbance by $41.7\%$ and $21.0\%$, respectively.

With too many directions ($N_q=18$), the quality of the VLM input itself degrades. As the number of annotated direction arrows increases, the arrows and labels crowd together and occlude the objects around the target, which are precisely the regions the VLM must inspect, as shown in Fig.~\ref{fig:qk}(c). The VLM is also required to distinguish $20^\circ$ differences from this cluttered image. As a result, the disturbance increases by $76.8\%$ and $34.1\%$, and the affected object count also rises, indicating that the retrieval direction itself is misjudged.

Overall, $N_q=12$ provides a good balance between angular resolution and the reliability of the VLM input, achieving the best results on all metrics. It also corresponds to the familiar clock convention, which provides an intuitive directional vocabulary for the VLM.

\section{Implementation Details}
\label{sec:imp_details}
\noindent \textbf{Construction of the candidate viewpoint set.} 
The candidate set is generated once offline over the fixed region of interest (ROI) on the tabletop, and is shared across all scenes. We first sample camera positions within an outer workspace region with a safety margin, so that the camera does not enter the cluttered area. For each sampled position, the camera is oriented toward a randomly sampled target point on the support surface within the ROI, and several roll angles around the optical axis are evaluated. For each orientation, we solve inverse kinematics and keep the solution with the highest manipulability. Candidates that cannot be reached from the home configuration are discarded. Finally, the remaining candidates are ranked by the number of ROI voxels within the camera frustum, and non-maximum suppression based on camera position and visible-voxel overlap is applied to obtain a diverse set of viewpoints. During active perception, the next viewpoint is adaptively selected from this set according to the current occupancy map of each scene (Eq.~4).

\noindent \textbf{Reachability.} 
Reachability is ensured for both the camera viewpoints and the grasped object. For the camera viewpoints, every candidate is verified to be kinematically reachable and plannable from the home configuration at construction time, and the camera positions are restricted to lie outside the region enclosing the ROI. For the grasped object, the target positions are sampled closer to the center of the workspace, so that a $15$~cm retrieval motion is feasible in any direction of the upper Fibonacci hemisphere. In addition, each scene is constructed with the target held at a verified grasp pose that the robot can reach from its home configuration, and only $0.8\%$ of the trials of our method failed due to inverse kinematics.

\end{document}